\documentclass[letterpaper]{article} 
\usepackage{aaai2026}  
\usepackage{times}  
\usepackage{helvet}  
\usepackage{courier}  
\usepackage[hyphens]{url}  
\usepackage{graphicx} 
\usepackage{natbib}  
\usepackage{caption} 
\usepackage{amsmath}
\usepackage{amssymb}

\nocopyright

\title{Reading Other Agents through a Self-Learned Forward Model:\\
A Minimal Case of Submentalizing}
\author{
    Aditya Ratan Jannali,
    Peter Vickers
}
\affiliations{
    Independent Researchers\\
    jadityaratan@gmail.com, ptrvickers@gmail.com
}

\begin{document}
\maketitle

\begin{abstract}
An agent that models its own actions treats itself as a hidden cause of its data.
Simulation theories of mindreading hold that the same model can be used to read others.
We test how far this goes in a toy world with a hidden layout.
We train two transformers on the outcomes of a single agent's interventions: a \emph{self-active} one conditioned on its actions, and a \emph{self-passive} one that never sees them.
The self-active model learns the world's geometry and which entities its actions control.
At inference, the models see only the effects of a second agent, an independent copy of the first, acting around a hidden goal location.
The self-active model locates the goal almost as accurately as the true per-entity probabilities; the self-passive model stays at chance.
A third, \emph{other-observing} model, trained only on the second agent, needs about $1.6\times10^5$ labeled training transitions to match the self-active one, which used $2\times10^4$ unlabeled ones.
The self-active model represents no beliefs or desires, only where the agent's own actions reach, and the goal enters only as a place where actions land.
This is submentalizing in a minimal form \cite{heyes2014submentalizing}.
But the self-active model is slow to tell an agent from a non-agent with the same flip rates, needing about 16 times as many observations as a model of joint flips.
\begingroup
\renewcommand{\thefootnote}{}
\footnotetext{Code at
\url{github.com/petervickers/reading-other-agents}.}
\endgroup
\end{abstract}

\section{Introduction}

A forward model of one's own actions underlies the sense of agency \citep{frith2000abnormalities}, and predicting the consequences of one's own actions is enough to recover the structure of space \citep{laflaquiere2019unsupervised,terekhov2016space}.
Simulation accounts hold that such models are used to understand others \citep{blakemore2001perception,gallese1998mirror,wolpert2003unifying}.
Heyes argues that adults' apparent implicit mindreading may reflect domain-general processes \citep{heyes2014submentalizing}, and that mirroring's self--other correspondence is learned from experience \citep{cook2014mirror,heyes2010mirror}.
In multi-agent RL, \citet{raileanu2018modeling} and \citet{wang2026metamind} reuse an agent's own model to infer another's goal; both observe the other agent's actions and represent goals explicitly.
Here neither holds: only the effects of actions are seen, and nothing represents a goal.

A model learned only from its own actions isolates the agentive dimension of the self, one dimension of the self-pattern \citep{gallagher2013pattern}. We then introduce another agent whose actions the model never sees, and ask whether the model can locate that agent's goal and tell whether it is there.
Because the model never meets another agent while learning, the setting also separates emergent from explicitly trained capacity, the question at the center of debates about theory of mind in large language models \citep{kosinski2024evaluating,ullman2023large}.

\begin{figure*}[t]
\centering
\includegraphics[width=0.94\textwidth]{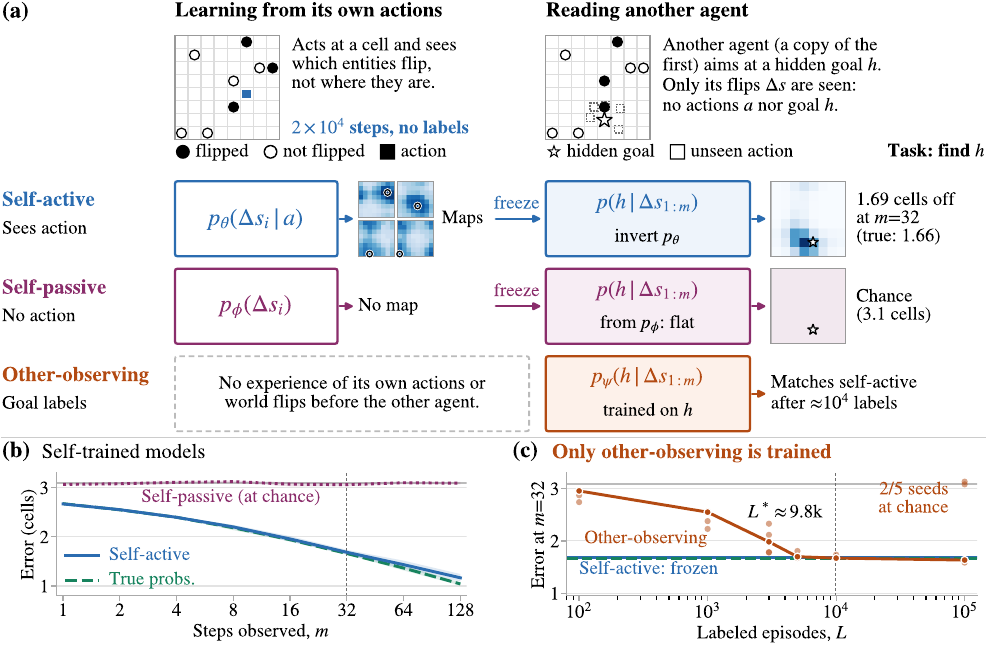}
\caption{(a)~The three models; the self-trained ones are frozen to read another agent (maps: seed 0, circles: true positions; posterior: one episode, $m{=}16$).
(b)~Error locating $h$ vs.\ steps observed $m$; mean ± 1 sd over 5 seeds.
(c)~Other-observing model's error at $m{=}32$ vs.\ labeled training episodes $L$. Dots show seeds and the line shows their median. We estimate $L^*$ by interpolating mean error across seeds against $\log L$ to match the self-active mean.}
\label{fig:main}
\end{figure*}

\section{Experiment}

\noindent\textbf{Learning by acting.} Our world is an $8\times8$ torus on which eight entities with binary states $s_i$ sit at fixed, hidden positions $x_i$.
At each step, the agent either does nothing ($u{=}0$) with $p=0.5$ or intervenes ($u{=}1$) at a uniformly sampled location $c$, so $a=(u,c)$.
An intervention strikes one of four responsive entities with distance-conditional probability $\propto\exp(-d(x_i,c)^2/2\sigma^2)$, $\sigma{=}2$; the struck entity flips ($\Delta s_i = 1$) with probability $0.9$ and the other three with $0.1$.
The four background entities flip with probability $0.5$ irrespective of the action of the agent.
We compare three models that differ in what they learn from.
A \emph{self-active} model, a 3-layer transformer with an MLP head per entity, learns $p_\theta(\Delta s_i \mid a)$ by maximum likelihood, and a \emph{self-passive} model, the same architecture, learns $p_\phi(\Delta s_i)$. Both learn from the same $N=2\times10^4$ observations. The third, \emph{other-observing} model never acts: from another agent's flips labeled with its goal $h$, it learns $p_\psi(h \mid \Delta s_{1:m})$ by maximum likelihood.
An entity's responsiveness,
$
r_i = \mathbb{E}\left[\log p_\theta(\Delta s_i \mid a) - \log p_\phi(\Delta s_i)\right],
$
estimates the mutual information $I(\Delta s_i; a)$ between its flips and the action, the contingency that developmental accounts use to separate self from others \citep{watson1972smiling,gergely1999early}; the responsive entities are the agent's reach.
The agent learns its reach and the map exactly in every seed (Fig.~\ref{fig:main}a; Appendix).

\noindent\textbf{Reading another agent.} A copy of the agent acts around a hidden goal $h$: its $t$-th action lands at $c_t \sim \mathcal{N}_{\text{torus}}(h,1)$, scattering about one cell around it.
The \textit{self-active} model sees only the flips, never the goal or actions.
For each candidate goal, it averages its frozen forward model over where an action might have landed, and multiplies across the $m$ observed actions. With a uniform prior over goals, we obtain:
\begin{equation}
\label{eq:goal}
p(h | \Delta s_{1:m}) \propto \prod_{t=1}^{m} \sum_{c} p(c | h)
\prod_{i} p_\theta(\Delta s_{t,i} | u{=}1, c).
\end{equation}
Only $p_\theta$ is learned; $p(c\mid h)$ is given.
Each scattered action provides weak evidence of $h$.
At $m=32$, the self-active model locates the goal within 1.69 cells (per-entity oracle: 1.66); the self-passive model stays at chance (Fig.~\ref{fig:main}b).
The other-observing model needs about $10^4$ labeled training episodes ($1.6\times10^5$ transitions) to match the self-active model (Fig.~1c), trained on $2\times10^4$ unlabeled transitions.

\noindent\textbf{Detecting an agent.}
For $m=32$, we average the episode likelihood on the right-hand side of Eq.~\ref{eq:goal} over a uniform prior on $h$. Our detection score is the log of this average minus the log marginal likelihood under the Beta--Bernoulli model.
Independent flips with different rates are trivially distinguished (AUC 1.00).
With rates matched to the agent's for each $h$, the difference is only detectable across entities: the non-agent flips each entity independently, while each of the agent's actions strikes exactly one entity.
The self-active model and the true per-entity probabilities barely detect this, both reaching AUC $0.63$.
The true joint model reaches $0.99$, as does a self-active model trained to predict joint flips (an 8-component Bernoulli mixture over the same $2\times10^4$ steps), and its goal error is unchanged ($1.68$ vs.\ $1.69$ cells).
The per-entity limit is one of efficiency rather than blindness, because averaging over the unknown $c$ still weakly couples entities, and the self-active AUC rises to $0.98$ at $m{=}512$, $16\times$ the steps.

\section{Discussion}
Reading another agent here is spatial inference over a map built by acting: the submentalizing claim in its most minimal form.
The difficulty of detecting an agent mirrors \citet{santiesteban2014avatars}, where a non-mental arrow produced the effects attributed to perspective-taking with an avatar.
Human agency detection errs the other way, readily seeing agents where there are none \citep{guthrie1993faces}.
The models stand for three positions: reusing a model of oneself (simulation), building a separate model of others by watching them (the third-person route of theory-theory), and modeling no agent at all.
The other-observing model needs goals as labels; the self-active model needs no labels, only a given scatter around goals.

\noindent\textbf{Limitations and next steps.} One fixed world; a cloned agent; given action scatter (relaxed in the Appendix).
Random actions establish agency as causal efficacy, not goal-directed control.
Reading agents with different kernels or responsive sets would require transforming the self-model, with distance from identity measuring self--other separation.

\appendix
\section{Appendix: Details and Further Results}

\noindent\textbf{Responsive set and map.} Background entities' $r_i$ are small but not exactly zero, so an entity counts as responsive if $r_i$ exceeds 10\% of the largest $r_i$; given the gap between the two groups, any cut-off from about 4\% to 60\% gives the same set.
Responsive entities have $r_i = 40$--$66\times10^{-3}$ nats and background entities below $1.5\times10^{-3}$ in every seed.
The rule was fixed from the agent's own learning, before any experiment with another agent.
We read the map from $p_\theta$, fitting each position to the predicted flip probabilities over all 64 locations under the kernel's form; for each responsive entity these correlate with the true kernel at $0.94$--$0.98$.
With a linear head instead of the MLP, no map is learned (error $3.12$): a linear head cannot combine which entity it is with where the action was.

\noindent\textbf{Reading the other agent.} As in training, flips are treated as independent given the action.
Each of 5 seeds is tested on 1{,}000 episodes, with $h$ drawn uniformly from the 64 locations.
Errors are $2.20$, $1.69$ and $1.17$ at $m{=}8$, $32$ and $128$, against $2.18$, $1.66$ and $1.04$ for the true probabilities; the self-passive model stays at $\approx3.1$.
With $N\le250$ steps of its own experience the agent is at chance; with $10^3$ it reaches $2.58$ at $m{=}8$, and with $5\times10^3$, $2.26$.

\noindent\textbf{No phantom goal.} When the other agent acts uniformly, with no goal, the self-active model's confidence matches that of the true per-entity probabilities within the spread across seeds: at $m{=}32$, its posterior entropy minus theirs is $-0.025\pm0.053$ nats ($-0.006\pm0.033$ with a goal).

\noindent\textbf{Training budgets.} Counts exclude validation data. The self-active and self-passive models use a separate $10^4$ transitions for checkpoint selection. The other-observing model uses 2{,}000 additional labeled episodes for early stopping. Training episode lengths are uniform from 1 to 32 steps (mean 16.5).

\noindent\textbf{Other-observing model.} Trained on episodes of $m\le32$ with $10^4$ labels, it falls behind the self-active model beyond its training length ($1.24$ vs.\ $1.17$ at $m{=}128$). With $10^5$ labels, three of five seeds surpass the self-active model at $m{=}32$, plausibly because it is not restricted to predicting each entity separately; the other two stay at chance.

\noindent\textbf{Without a given scatter.} We replace $p(c \mid h)$ in Eq.~\ref{eq:goal} with a distribution $q(c)$ over the 64 locations, fitted to each episode by EM: $\max_q \prod_t \sum_c q(c) \prod_i p_\theta(\Delta s_{t,i} \mid u{=}1, c)$.
This assumes only that the other agent acts from a fixed distribution over the agent's own action space; the goal estimate is the circular mean of $q$ on the torus.
The self-active model's error is then $2.24$, $1.77$ and $1.38$ at $m{=}8$, $32$ and $128$, against $2.27$, $1.77$ and $1.38$ for the true probabilities.
Without the scatter both are less accurate than with it, but the self-active model still matches the true probabilities.

\bibliography{aaai2026}

@article{heyes2014submentalizing,
  author  = {Heyes, Cecilia},
  title   = {Submentalizing: {I} Am Not Really Reading Your Mind},
  journal = {Perspectives on Psychological Science},
  volume  = {9},
  number  = {2},
  pages   = {131--143},
  year    = {2014}
}

@article{heyes2010mirror,
  author  = {Heyes, Cecilia},
  title   = {Where Do Mirror Neurons Come From?},
  journal = {Neuroscience \& Biobehavioral Reviews},
  volume  = {34},
  number  = {4},
  pages   = {575--583},
  year    = {2010}
}

@article{cook2014mirror,
  author  = {Cook, Richard and Bird, Geoffrey and Catmur, Caroline and Press, Clare and Heyes, Cecilia},
  title   = {Mirror Neurons: From Origin to Function},
  journal = {Behavioral and Brain Sciences},
  volume  = {37},
  number  = {2},
  pages   = {177--192},
  year    = {2014}
}

@article{watson1972smiling,
  author  = {Watson, John S.},
  title   = {Smiling, Cooing, and ``The Game''},
  journal = {Merrill-Palmer Quarterly},
  volume  = {18},
  number  = {4},
  pages   = {323--339},
  year    = {1972}
}

@incollection{gergely1999early,
  author    = {Gergely, Gy{\"o}rgy and Watson, John S.},
  title     = {Early Socio-Emotional Development: Contingency Perception and the Social-Biofeedback Model},
  booktitle = {Early Social Cognition: Understanding Others in the First Months of Life},
  editor    = {Rochat, Philippe},
  publisher = {Lawrence Erlbaum Associates},
  pages     = {101--136},
  year      = {1999}
}

@inproceedings{laflaquiere2019unsupervised,
  author    = {Laflaqui{\`e}re, Alban and Garcia Ortiz, Michael},
  title     = {Unsupervised Emergence of Egocentric Spatial Structure from Sensorimotor Prediction},
  booktitle = {Advances in Neural Information Processing Systems},
  volume    = {32},
  year      = {2019}
}

@article{terekhov2016space,
  author  = {Terekhov, Alexander V. and O'Regan, J. Kevin},
  title   = {Space as an Invention of Active Agents},
  journal = {Frontiers in Robotics and AI},
  volume  = {3},
  pages   = {4},
  year    = {2016}
}

@article{kosinski2024evaluating,
  author  = {Kosinski, Michal},
  title   = {Evaluating Large Language Models in Theory of Mind Tasks},
  journal = {Proceedings of the National Academy of Sciences},
  volume  = {121},
  number  = {45},
  pages   = {e2405460121},
  year    = {2024}
}

@article{ullman2023large,
  author  = {Ullman, Tomer},
  title   = {Large Language Models Fail on Trivial Alterations to Theory-of-Mind Tasks},
  journal = {arXiv preprint arXiv:2302.08399},
  year    = {2023}
}

@article{wolpert2003unifying,
  author  = {Wolpert, Daniel M. and Doya, Kenji and Kawato, Mitsuo},
  title   = {A Unifying Computational Framework for Motor Control and Social Interaction},
  journal = {Philosophical Transactions of the Royal Society of London. Series B: Biological Sciences},
  volume  = {358},
  number  = {1431},
  pages   = {593--602},
  year    = {2003}
}

@article{gallese1998mirror,
  author  = {Gallese, Vittorio and Goldman, Alvin},
  title   = {Mirror Neurons and the Simulation Theory of Mind-Reading},
  journal = {Trends in Cognitive Sciences},
  volume  = {2},
  number  = {12},
  pages   = {493--501},
  year    = {1998}
}

@article{gallagher2013pattern,
  author  = {Gallagher, Shaun},
  title   = {A Pattern Theory of Self},
  journal = {Frontiers in Human Neuroscience},
  volume  = {7},
  pages   = {443},
  year    = {2013}
}

@article{frith2000abnormalities,
  author  = {Frith, Christopher D. and Blakemore, Sarah-Jayne and Wolpert, Daniel M.},
  title   = {Abnormalities in the Awareness and Control of Action},
  journal = {Philosophical Transactions of the Royal Society of London. Series B: Biological Sciences},
  volume  = {355},
  number  = {1404},
  pages   = {1771--1788},
  year    = {2000}
}

@inproceedings{raileanu2018modeling,
  author    = {Raileanu, Roberta and Denton, Emily and Szlam, Arthur and Fergus, Rob},
  title     = {Modeling Others using Oneself in Multi-Agent Reinforcement Learning},
  booktitle = {Proceedings of the 35th International Conference on Machine Learning},
  series    = {Proceedings of Machine Learning Research},
  volume    = {80},
  pages     = {4257--4266},
  year      = {2018}
}

@article{santiesteban2014avatars,
  author  = {Santiesteban, Idalmis and Catmur, Caroline and Hopkins, Senan Coughlan and Bird, Geoffrey and Heyes, Cecilia},
  title   = {Avatars and Arrows: Implicit Mentalizing or Domain-General Processing?},
  journal = {Journal of Experimental Psychology: Human Perception and Performance},
  volume  = {40},
  number  = {3},
  pages   = {929--937},
  year    = {2014}
}

@book{guthrie1993faces,
  author    = {Guthrie, Stewart Elliott},
  title     = {Faces in the Clouds: A New Theory of Religion},
  publisher = {Oxford University Press},
  address   = {New York},
  year      = {1993}
}

@article{blakemore2001perception,
  author  = {Blakemore, Sarah-Jayne and Decety, Jean},
  title   = {From the Perception of Action to the Understanding of Intention},
  journal = {Nature Reviews Neuroscience},
  volume  = {2},
  number  = {8},
  pages   = {561--567},
  year    = {2001}
}

@article{wang2026metamind,
  author  = {Wang, Lingyi and Shelim, Rashed and Saad, Walid and Ramakrishna, Naren},
  title   = {{MetaMind}: General and Cognitive World Models in Multi-Agent Systems by Meta-Theory of Mind},
  journal = {arXiv preprint arXiv:2603.00808},
  year    = {2026}
}

\end{document}